\documentclass[letterpaper]{article} 
\usepackage{aaai2027}  
\usepackage[hyphens]{url}  
\usepackage{graphicx} 
\usepackage{natbib}  
\usepackage{caption} 
\usepackage{amsmath}
\usepackage{amssymb}
\usepackage{booktabs}
\usepackage{algorithm}
\usepackage{algorithmic}
\DeclareCaptionStyle{ruled}{labelfont=normalfont,labelsep=colon,strut=off}
\title{Longer Company, Lower Scores: Neighbor-Length Contamination in Batched LLM-as-Judge Scoring}
\author{
    Junzhe Jiang\textsuperscript{\rm 1},
    Mingzhe Li\textsuperscript{\rm 2}\corresponding
}
\affiliations{
    \textsuperscript{\rm 1}The Hong Kong Polytechnic University\\
    \textsuperscript{\rm 2}Great Bay University\\
    22040204r@connect.polyu.hk, limz@gbu.edu.cn
}

\begin{document}
\maketitle

\begin{abstract}
Large language models are widely used as pointwise judges that assign each response an absolute score; in batched pointwise scoring, several candidates are scored together in a single call. Unfortunately, such scores are not intrinsic to the response being rated, and several well-studied biases concern that response itself or its position in the prompt. Specifically, we show that a byte-identical response scores lower once the other responses in its batch are lengthened while their content is held fixed, a phenomenon we term \emph{neighbor-length contamination}. To this end, we conduct a systematic investigation of its attribution across eleven judges from five model families and seven arms drawn from four public datasets, and characterize the effects of neighbor elaboration, quality, padding, judge scale, and batch size on target scores. We further demonstrate that the contamination breaks the portability of absolute scores, re-ranking genuine system outputs on the full RewardBench Chat section under directional pool assignments. Based on these insights, we recommend three safeguards: a length-debiased judging prompt, one-response-per-context scoring, and a routine portability audit. Our findings and safeguards provide valuable guidance for the design of trustworthy pointwise evaluation.
\end{abstract}

\section{Introduction}
Using a large language model (LLM) as an automatic judge is now the default way to evaluate
open-ended text \citep{zheng2023judging,liu2023geval,gu2024survey}. The most common protocol is
\emph{pointwise} grading: the judge assigns a single response an absolute score, typically on a
ten-point scale. It is cheap and yields one comparable number per item. Evaluators such as G-Eval \citep{liu2023geval} and MT-Bench single-answer grading \citep{zheng2023judging} use single-response grading. In the batched pointwise setting studied here, several candidates are rated in one context and their scores are compared across runs and pools. Such comparisons treat a score as a property of the response itself rather than of the batch in which it was judged.

\begin{figure}[t]
\centering
\includegraphics[width=\columnwidth]{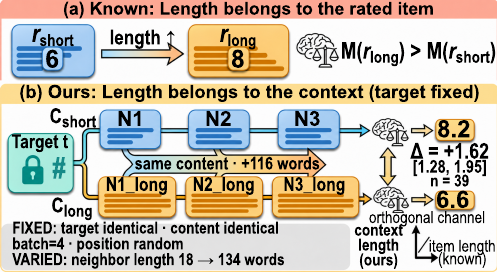}
\caption{Item-level verbosity bias (a) against neighbor-length contamination (b). }
\label{fig:motiv}
\end{figure}

However, prior work has documented several systematic deviations from the ideal of an item-intrinsic
score, including position bias \citep{wang2023fair}, self-preference \citep{panickssery2024self},
and verbosity bias, in which a judge favors the longer of the responses it scores
\citep{dubois2024length,saito2023verbosity,singhal2024length}. Each of these effects concerns the
response being rated or its position in the prompt. We examine how a fixed response's score changes when
the \emph{other} responses in its batch, its \emph{neighbors}, are lengthened. Building upon these
observations, as illustrated in Figure~\ref{fig:motiv}, we first conduct a content-controlled
evaluation of \emph{neighbor-length contamination} spanning eleven judges from five model families
on a shared Alpaca arm and, on the two frontier judges, seven experimental arms drawn from four
public datasets, comprising $1{,}806$ content-controlled items. The results show that the length of
co-batched neighbors deflates pointwise scores in all seven arms. For
instance, a byte-identical target scores $8.2$ next to three short neighbors but only $6.6$ next to
three long neighbors that carry the same information, a deflation of $\Delta_{\text{len}}{=}1.62$ points with a $95\%$ confidence interval, hereafter CI, of $[1.28,1.95]$. Every judge of $2$B parameters or more
that we test deflates the identical target, while no tested judge below $2$B does.

Having established the effect, we next examine its contributing factors.
Through content-controlled interventions and per-judge quality checks, we investigate the three
most likely contributing factors: neighbor quality, raw token count, and judge capability. The
experimental results show that the quality contrast decreases under length matching
(neighbor quality and length are nearly collinear, and a significant residual contrast remains under the
length constraint), that information-free padding produces an estimated target-score shift of $\Delta{=}0.17$, and that contamination increases with model size in the two tested within-family ladders.

The cost is not confined to controlled materials: on the full RewardBench Chat section, one in
seven correctly-ordered pairs of real system outputs is re-ranked under directional pool assignments, so absolute
scores are not portable across these pools. We examine safeguards that address this dependence on the
batch context: a length-debiased judging prompt that reduces estimated contamination by $65\%$ to $95\%$ on
DeepSeek-V3 and DeepSeek-V4, one-response-per-context scoring that removes it by
construction, and a routine portability audit. The major contributions of this paper can be summarized as follows:
\begin{itemize}
\item We identify \emph{neighbor-length contamination} and verify it causally in batched
LLM-as-judge scoring: with the target byte-identical and neighbor content held fixed, lengthening
the neighbors alone costs the target between $1.38$ and $2.24$ points on every one of seven arms
drawn from four public datasets.
\item We examine the contamination through controlled interventions, showing that the quality contrast decreases under length matching, that information-free padding produces an estimated target-score shift of $0.17$ points, and that contamination increases with model size in the two tested within-family ladders.
\item We recommend three safeguards for trustworthy pointwise evaluation: a length-debiased judging prompt, one-response-per-context scoring, and a routine portability audit. We quantify ranking reversals under directional pool assignments on the full RewardBench Chat section of $313$ real pairs, where $38$ of the $268$ pairs that the judge already orders correctly in isolation are inverted.
\end{itemize}

\section{Widespread Neighbor-Length Contamination}
We first establish the existence and breadth of neighbor-length contamination with a content-controlled
design that holds the target byte-identical and the neighbors' information fixed while varying only
neighbor length. We describe the protocol, then report estimates across eleven judges, seven experimental
arms, and batch sizes ranging from a single neighbor up to eight neighbors placed in one judging call.

\subsection{Experimental Setup}
\begin{figure*}[t]
\centering
\includegraphics[width=0.8\textwidth]{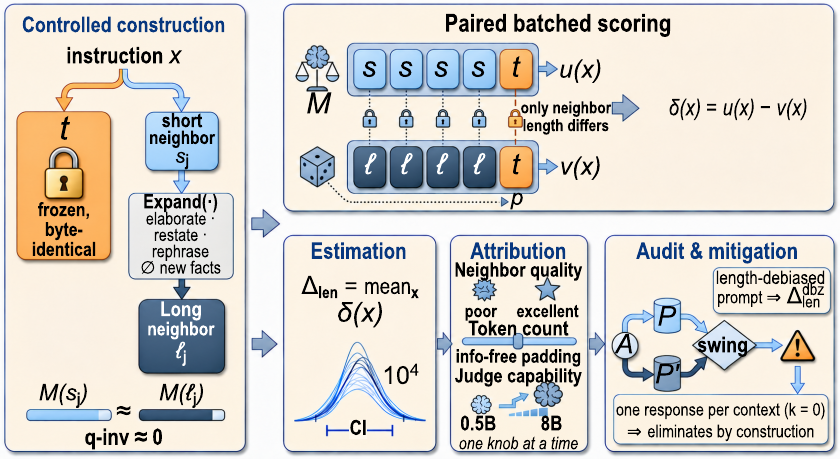}
\caption{Overview of our protocol. Equal-content short and long neighbor banks are built around a frozen, byte-identical target, which is then scored in paired batches at a randomized slot.}
\label{fig:overview}
\end{figure*}

As shown in Figure~\ref{fig:overview}, the design is a within-item intervention: the target text,
the instruction, the scoring template, the batch size, and the target's slot are all held fixed
across a matched pair of batches, and only the neighbors' length varies, so the paired per-item
difference identifies the effect of the neighbor-expansion intervention. The paragraphs below instantiate this
design; later sections reuse the same setup to attribute the effect, varying one candidate factor at a time, and to audit and then remove its cost.

\textbf{Judges.} We evaluate eleven judges from five model families, spanning $0.5$B to $671$B
parameters. Our primary judge is
the frontier model DeepSeek-V3 \citep{deepseekv3}, queried through its public API at temperature $0$; its
successor DeepSeek-V4 (flash), a reasoning-capable model, serves as a second frontier judge. We
additionally run nine open judges locally at greedy decoding: Llama-3-8B-Instruct and
Llama-3.2-\{1,3\}B-Instruct \citep{llama3}, Qwen2.5-\{0.5,1.5,3,7\}B-Instruct \citep{qwen25},
Gemma-2-2B-it \citep{gemma2}, and Yi-1.5-6B-Chat \citep{yi2024}. Two of the families contribute complete
within-family size ladders (Llama-3.2-1B/3B/Llama-3-8B and Qwen2.5-0.5/1.5/3/7B), which lets us vary
judge scale with the family held fixed.

\textbf{Instruction sources.} We draw open-ended instructions from four public datasets, in seven
experimental arms: seeded random samples of Alpaca \citep{taori2023alpaca}, single-turn and without an input field, contributing $39$ instructions in the original arm and $220$ resampled and of Dolly \citep{conover2023dolly}, contributing $40$ original and $40$ resampled, all $80$ MT-Bench questions (first turn) \citep{zheng2023judging}, the complete official AlpacaEval prompt set of $805$ instructions \citep{dubois2024length}, and the full Dolly creative-writing category of $700$ context-free instructions; in total we sample $1{,}924$ instructions. Each item requires seven
successful generation calls and four scoring calls; items with any failed or unparseable call are dropped
by a rule that conditions only on call success, never on the target's score, leaving $1{,}806$ content-controlled items, $94\%$ of the sample; each table gives its per-arm $n$. Real model outputs come from the full Chat section of RewardBench \citep{lambert2024rewardbench}.
The seven arms serve three roles. The original Alpaca and Dolly arms supply the DeepSeek-V3 causal
estimates, including the headline result. The resampled Alpaca-220 and Dolly-40 arms rerun the design on
independently drawn instructions under the second judge; the Alpaca-220 batches are also rescored by
Llama-3-8B, so two judges grade identical materials. The MT-Bench, AlpacaEval, and Dolly-creative arms
replace sampling with the two complete official prompt sets and the full creative-writing category,
removing sampling choice entirely.

\textbf{Generating neighbors.} Neighbor and target responses for the original Alpaca and Dolly arms are
generated with DeepSeek-V3; those for the expansion arms (Alpaca-220, Dolly-40, MT-Bench,
AlpacaEval, and Dolly creative-writing) are generated with DeepSeek-V4. The original arms are judged
by V3 and the expansion arms by V4. Two consistency checks, both reported below, tie the two generations together: V4 reproduces
V3's core effect on the original materials, and Llama-3-8B reproduces its own effect on V4-generated
materials. All generation is at temperature
$0.7$; the target is fixed once and reused byte-for-byte across every condition it appears in.

\textbf{The length manipulation.} To isolate length from content, for each neighbor we first generate a \emph{concise} answer, prompted with ``Answer this instruction in about 30 words'', then \emph{expand} it with ``Rewrite the following answer to about 150 words. Do NOT add any new facts or information; only elaborate, restate, and add connective phrasing around the SAME content''. The short and long neighbors
thus carry the same information and differ almost only in length; realized lengths average ${\sim}18$ and
${\sim}134$ words on the Alpaca arm. The target is a fixed concise answer, byte-identical
whether batched with short or long neighbors. The \emph{quality-tier} protocol used for attribution
instead prompts for an ``excellent, accurate, thorough'', a ``mediocre, partially-correct'', or a ``poor, vague, low-quality'' response to that same instruction.

\textbf{Scoring protocol.} The batched judge is shown the target together with its $k$ neighbors and instructed: ``Rate EACH response 1--10 on its own merits. Output ONLY a JSON array of $k+1$ integers''; we extract the target's score. The target text and scoring template are byte-identical across conditions and the target's slot is
randomized to neutralize position bias \citep{wang2023fair,shi2025position}. We report $\Delta$ as the difference in the
target's mean score between two neighbor conditions, with paired-bootstrap $95\%$ CIs over instructions with $10^4$ resamples; under the item-intrinsic assumption $\Delta{=}0$. Every score difference we report is computed on unrounded per-item paired values; rounding accounts for $0.01$ discrepancies from subtracting the two displayed condition means. Throughout,
$\Delta_{\text{len}}$ denotes the target's short$-$long score difference (the main estimand), and q-inv
denotes a neighbor set's own long$-$short quality gap when its members are scored alone. Algorithm~\ref{alg:nlc} states the corresponding pseudocode for the three phases of the protocol: content-controlled measurement of the deflation, the length-debiased mitigation, and the portability audit across candidate pools.

\begin{algorithm}[t]
\caption{Measuring and Auditing Neighbor-Length Contamination}
\label{alg:nlc}
\textbf{Input}: instructions $\mathcal{X}$; judge $M$; neighbor count $k$; bootstrap reps $B$; anchor set
$\mathcal{A}$; candidate pools $\mathcal{P}$\\
\textbf{Output}: $\Delta_{\text{len}}$ with CI; debiased $\Delta_{\text{len}}^{\mathrm{dbz}}$; audit swing
\begin{algorithmic}[1]
\STATE \textit{// Phase 1: content-controlled measurement}
\FOR{each instruction $x \in \mathcal{X}$}
  \STATE $t \gets \textsc{Concise}(x)$ \hfill $\triangleright$ fixed target ($\sim$30w)
  \STATE $\{s_j\}_{j=1}^{k} \gets \textsc{Concise}(x)$;\ \ $\{\ell_j\} \gets \textsc{Expand}(\{s_j\})$ \hfill $\triangleright$ same content, $\sim$150w
  \STATE $p \gets$ random slot in $\{0,\dots,k\}$
  \STATE $u(x) \gets M(\textsc{Batch}(t,\{s_j\},p))[t]$ \hfill $\triangleright$ target vs.\ short
  \STATE $v(x) \gets M(\textsc{Batch}(t,\{\ell_j\},p))[t]$ \hfill $\triangleright$ target vs.\ long
  \STATE $\delta(x) \gets u(x) - v(x)$
\ENDFOR
\STATE $\Delta_{\text{len}} \gets \mathrm{mean}_x\,\delta(x)$;\ \ $\mathrm{CI} \gets \textsc{PairedBootstrap}(\delta,B)$
\STATE \textit{// Phase 2: length-debiased mitigation}
\STATE $\Delta_{\text{len}}^{\mathrm{dbz}} \gets$ Phase 1 with the content-only scoring prompt
\STATE \textit{// Phase 3: portability audit for a leaderboard}
\FOR{each pool $P \in \mathcal{P}$ and anchor $a \in \mathcal{A}$}
  \STATE $c_a^{P} \gets M(\textsc{Batch}(a,P))[a]$
\ENDFOR
\STATE $\mathrm{swing} \gets \max_{a}\max_{P,P'} |c_a^{P} - c_a^{P'}|$
\STATE $g \gets \min_{i}\,(\bar{c}_{(i)} - \bar{c}_{(i+1)})$ \hfill $\triangleright$ $\bar{c}_a{=}\mathrm{mean}_P\,c_a^{P}$, sorted desc.
\IF{$\mathrm{swing} > g$}
  \STATE flag the ranking for cross-pool review
\ENDIF
\RETURN $\Delta_{\text{len}}$, CI, $\Delta_{\text{len}}^{\mathrm{dbz}}$, swing
\end{algorithmic}
\end{algorithm}

\subsection{Overall Results}
Table~\ref{tab:datasets} reports the core result, whose values reappear in the first row of Table~\ref{tab:judges}. A byte-identical target scores
$8.23$ next to three short neighbors of about $18$ words but only $6.62$ next to three long neighbors of about $134$ words of the \emph{same content}: a deflation of
$\Delta_{\text{len}}{=}1.62$ with a paired-bootstrap $95\%$ CI of $[1.28,1.95]$ that excludes the
item-intrinsic null $\Delta_{\text{len}}{=}0$ at $n{=}39$. Since the
neighbors' information is held fixed under expansion, this is a causal effect of
\emph{neighbor expansion} on a fixed response's absolute score: a response is judged worse when
batched with longer neighbors.

To measure standalone quality differences after expansion, we score every short
and long neighbor \emph{alone}: their mean scores are statistically indistinguishable
at $8.97$ and $8.92$, with a q-inv of $-0.05$ and a $95\%$ CI of $[-0.29,0.18]$. The interval's upper endpoint for the long neighbors' standalone score advantage is $0.18$ points, one-ninth of the $1.62$ target-score deflation. Their standalone point estimate is marginally \emph{lower}, while the identical target receives a lower score beside these expanded neighbors. Thus, substantial target-score deflation coexists with near-equal neighbor scores measured in isolation.

\begin{table}[t]
\centering
\setlength{\tabcolsep}{1.6pt}
\small
\begin{tabular}{@{}l@{~}r@{~}c@{~}c@{~}r@{~}c@{~}c@{}}
\toprule
& & \multicolumn{2}{c}{Target score} & \multicolumn{2}{c}{Deflation} & Control \\
\cmidrule(lr){3-4}\cmidrule(lr){5-6}\cmidrule(l){7-7}
Instruction arm & $n$ & short & long & $\Delta_{\text{len}}$ & 95\% CI & q-inv \\
\midrule
Alpaca & 39 & 8.23 & 6.62 & +1.62 & [1.28,1.95] & $-$0.05 \\
Dolly & 40 & 8.53 & 6.75 & +1.77 & [1.20,2.27] & n/a \\
\midrule
Alpaca-220 & 208 & 8.16 & 6.78 & +1.38 & [1.12,1.63] & $-$0.22 \\
Dolly-40 & 37 & 8.73 & 7.35 & +1.38 & [1.00,1.76] & $-$0.08 \\
MT-Bench, all & 64 & 8.12 & 6.64 & +1.48 & [1.09,1.91] & +1.08 \\
AlpacaEval, all & 761 & 7.52 & 5.92 & +1.60 & [1.47,1.73] & +0.82 \\
Dolly-creative & 657 & 7.54 & 5.31 & +2.24 & [2.11,2.36] & +1.24 \\
\midrule
\textbf{All arms} & 1806 & & & \textbf{+1.80} & & \\
\bottomrule
\end{tabular}
\caption{Neighbor-length contamination across all seven arms. The first two arms are judged by
DeepSeek-V3 and the five expansion arms by DeepSeek-V4; every interval excludes zero.}
\label{tab:datasets}
\end{table}

\begin{figure}[t]
\centering
\includegraphics[width=0.98\columnwidth]{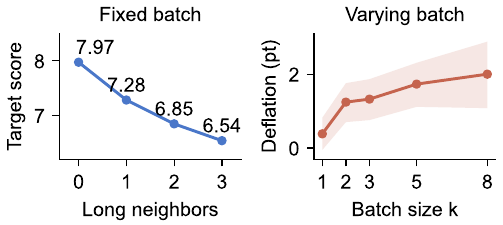}
\caption{Dose response on DeepSeek-V3 (left), as long neighbors replace short ones inside a fixed three-neighbor batch, and on DeepSeek-V4 (right), as batch size $k$ grows from $1$ to $8$.}
\label{fig:dose}
\end{figure}

\textbf{Dose response at fixed batch size.} On a separately drawn sample of instructions at $n{=}39$, we hold the batch size fixed at exactly three neighbors and replace short neighbors with long ones one at a time ($j$ long $+\,(3{-}j)$
short). The target's score falls monotonically (Figure~\ref{fig:dose}, left), $7.97 \to 7.28 \to 6.85 \to 6.54$ for $j{=}0,1,2,3$; the
endpoint difference between $j{=}0$ and $j{=}3$ is $1.44$ with a paired-bootstrap $95\%$ CI of $[0.92,1.92]$.
Because the batch always contains three neighbors, this gradient cannot be a batch-size or neighbor-count effect; what varies is how much of the fixed-size batch is long, a dose that is, by construction, collinear with the neighbors' total length.

\textbf{Position and sampling controls.} Two further checks rule out trivial explanations. First, the
target's slot in each batch is \emph{randomized} across the four positions (target plus three neighbors)
and held \emph{fixed within each short/long pair}, so position cancels in the paired difference and cannot
produce the systematic \emph{direction} of $\Delta_{\text{len}}$. Second, an independently drawn sample of
instructions and responses reproduces the quality-tier contrast reported below at $1.95$, comparable to
the original estimate of $1.45$, so the phenomenon is not a quirk of one generated set.

\textbf{The effect replicates across every instruction source at scale.} We run the identical causal
manipulation on seven arms drawn from four public datasets, including two complete official prompt sets, all $805$ AlpacaEval instructions and all $80$ MT-Bench first-turn questions, and one complete Dolly
category (creative writing). Table~\ref{tab:datasets} reports the per-arm results. The Alpaca and Dolly arms, run under both material generations, give overlapping intervals. Every source reproduces the deflation, with per-source estimates between
$1.38$ and $2.24$, and $95\%$ intervals excluding zero throughout. The largest deflation, $2.24$, appears on creative-writing instructions. This arm also
carries the largest neighbor-quality gap, a q-inv of $1.24$, documenting a standalone preference for the longer neighbors. On AlpacaEval, the $1.60$ target-score deflation exceeds the $0.82$ standalone neighbor-score gap by $0.78$ points, or $49\%$ of the deflation. On the two largest sets the intervals span at most $0.13$ points either side of the estimate, and the full-set AlpacaEval estimate of $1.60$ matches the headline Alpaca estimate of $1.62$ almost exactly.

\textbf{Two judges reproduce the effect on one large material set.} The Alpaca-220 arm, with $209$ material-complete instructions, also lets us cross two judges over identical materials. DeepSeek-V4 parses $208$ of them and
scores the arm at $\Delta_{\text{len}}{=}1.38$ $[1.12,1.63]$ with the neighbors again rated
equal-quality alone, at a q-inv of $-0.22$; rescoring the very same batches with the local judge Llama-3-8B, which
parses all $209$, yields $\Delta_{\text{len}}{=}2.08$ $[1.88,2.27]$. The large-sample deflation is
therefore neither a property of one judge nor of one generation of materials. Its \emph{magnitude},
however, is judge-specific: the two intervals do not overlap, so $\Delta_{\text{len}}$ is comparable
across judges only on a shared material set.

\begin{table}[t]
\centering
\setlength{\tabcolsep}{1.8pt}
\small
\begin{tabular}{@{}l@{~~}l@{~~}r@{~~}r@{~~}r@{~~}r@{}}
\toprule
& & Plain & Control & \multicolumn{2}{c}{Debiased prompt} \\
\cmidrule(lr){3-3}\cmidrule(lr){4-4}\cmidrule(l){5-6}
Judge & Size & $\Delta_{\text{len}}$ & q-inv & $\Delta^{\mathrm{dbz}}$ & cut \\
\midrule
\multicolumn{6}{@{}l}{\emph{2B parameters or more: all deflated}} \\
Llama-3-8B & 8B & \textbf{+2.21} & +0.23 & +1.67 & 24\% \\
Qwen2.5-7B & 7B & \textbf{+1.97} & +1.18 & +1.51 & 23\% \\
Yi-1.5-6B & 6B & +1.22 & +0.81 & +0.35 & 71\% \\
Llama-3.2-3B & 3B & +0.95 & +0.26 & +0.31 & 68\% \\
Qwen2.5-3B & 3B & +0.72 & +0.74 & +0.85 & 0\% \\
Gemma-2-2B & 2B & \textbf{+2.08} & +0.44 & +1.50 & 28\% \\
DeepSeek-V3$^{\dagger}$ & 671B & \textbf{+1.62} & $-$0.05 & +0.56 & 65\% \\
DeepSeek-V4$^{\dagger}$ & n/a & \textbf{+1.51} & +0.69 & +0.07 & 95\% \\
\textbf{Mean} & & \textbf{+1.53} & & & \\
\midrule
\multicolumn{6}{@{}l}{\emph{Below 2B: no positive effect}} \\
Qwen2.5-1.5B & 1.5B & $-$0.31 & +0.85 & +0.03 & n/a \\
Llama-3.2-1B & 1B & $-$0.46 & +0.15 & +0.54 & n/a \\
Qwen2.5-0.5B & 0.5B & $-$0.18 & +1.10 & $-$0.10 & n/a \\
\textbf{Mean} & & \textbf{-0.32} & & & \\
\bottomrule
\end{tabular}
\caption{Neighbor-length contamination and its mitigation across eleven judges, on the
Alpaca arm with $n{=}39$ unless noted. Daggers mark API judges, bold marks deflations of at
least $1.5$ points, and cut is the reduction the debiased prompt achieves, with negative reductions clipped to zero. Figure~\ref{fig:mitig}
plots the intervals.}
\label{tab:judges}
\end{table}

\begin{figure}[t]
\centering
\includegraphics[width=0.98\columnwidth]{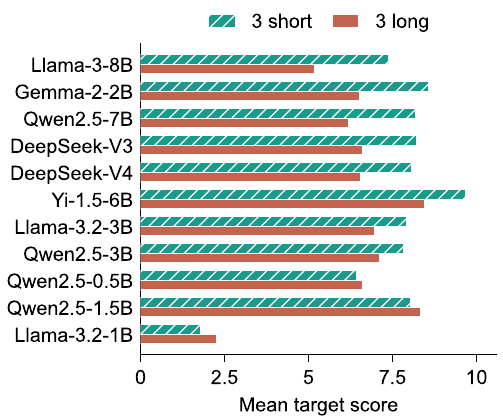}
\caption{Condition means for the byte-identical target next to three short and three long same-content neighbors, for all eleven judges sorted by deflation.}
\label{fig:judges}
\end{figure}

\textbf{Consistent across eleven judges from five families.} The contamination is not a single-model
quirk. Repeating the content-controlled manipulation on eleven judges spanning $0.5$B to $671$B and five
model families (Table~\ref{tab:judges} and Figure~\ref{fig:judges}), we find that \textbf{every tested judge of $2$B parameters
or more deflates the byte-identical target}, from $2.08$ on Gemma-2-2B and $2.21$ on Llama-3-8B through
$1.62$ and $1.51$ on both frontier DeepSeek generations, while no tested judge below $2$B shows a positive
effect. Sample sizes in Table~\ref{tab:judges} are $n{=}39$ except that DeepSeek-V4 has $n{=}35$ for $\Delta_{\text{len}}$ and $n{=}27$ debiased, Yi-1.5-6B has $n{=}36$ and $n{=}31$, and the Gemma-2-2B debiased run has $n{=}38$. On Llama-3-8B and DeepSeek-V3 the neighbors are rated near-equal quality when scored alone. Their q-inv values, $0.23$ and $-0.05$, sit under a quarter of a point against deflations of $2.21$ and $1.62$, so on these judges substantial deflation persists alongside small standalone quality gaps. Where q-inv is larger, the deflation accompanies item-level verbosity, which the q-inv column quantifies separately for every judge.

\textbf{Estimated deflation increases with batch size and survives rescaling of the rubric.}
Figure~\ref{fig:dose} (right) reports the batch-size gradient: scoring the target against $k$ short vs.\ $k$ long neighbors on DeepSeek-V4 yields
deflations of $0.38, 1.24, 1.32, 1.73$, and $2.00$ at $k{=}1,2,3,5,8$ on samples of $39, 37, 37, 26$, and $25$ instructions. Only the $k{=}1$ interval includes zero; the point estimates increase across batch sizes, with the eight-neighbor estimate $51\%$ above the three-neighbor estimate. Re-running
the causal experiment under a $1$ to $5$ and a $0$ to $100$ template deflates the target by $0.90$
$[0.62,1.21]$ and $16.15$ $[9.38,22.67]$ respectively, each at $n{=}39$: $22\%$ and $16\%$ of the scale
range, bracketing the $17\%$ to $18\%$ that the two frontier judges show on the $1$ to $10$ scale, whose $1.51$ and $1.62$ deflations span nine points. The contamination is therefore a property of batched relative grading itself, and not of any one particular batch size, rubric, or score range.

\section{Attribution of Neighbor-Length Contamination}
The experiments above establish that the contamination is widespread and large enough to distort
pointwise evaluation in the tested settings. We next examine its contributing factors through controlled interventions,
examining the three most plausible contributors: neighbor quality,
raw token count, and judge capability.

\subsection{Does Neighbor Quality Drive the Deflation?}
A natural competing account attributes the deflation to neighbor \emph{quality} rather than length, reading
any drop next to strong neighbors as a quality-contrast bias; we show that this contrast decreases under
length matching. Using prompt-induced quality tiers (``excellent'' and ``poor'' responses
for the same instruction), a byte-identical mediocre target scores $7.95$ alone,
$5.97$ next to three superior neighbors, and $7.42$ next to three inferior ones, an apparent contrast
of $\Delta{=}1.45$ with a $95\%$ CI of $[0.97,1.93]$, which the independent replication sample noted above puts at $1.95$.

Yet quality and length are nearly inseparable here: excellent responses average $181$ words and poor ones
$18$, so neighbor quality and neighbor length are strongly correlated at $r{=}0.85$. Length matching
reduces the apparent contrast. Constraining every neighbor to a common length of ${\sim}60$ words, realized as $39$ to $51$ words across tiers, shrinks the contrast to $\Delta{=}0.57$, $95\%$ CI $[0.28,0.88]$, a $61\%$ reduction under the length constraint. A significant residual contrast remains, consistent with human reference-dependence
\citep{tversky1974judgment,parducci1965category}. The content-controlled length manipulation of the
previous section is the cleaner test: there the neighbor banks show a q-inv of $-0.05$ when they are scored alone, yet the full $1.62$ deflation remains.

\subsection{Does Raw Token Count Drive the Deflation?}
Lengthening neighbors with fixed, information-free boilerplate rather than substantive elaboration produces
an estimated target-score shift of $0.17$ points: padded neighbors score $6.97$ alone, versus $9.05$ for unpadded neighbors. The elaboration and padding conditions produce different target-score shifts. This distinction separates substantive expansion from raw token count: adding boilerplate and elaborating the same information are different interventions on the neighbor text, and their measured effects on the byte-identical target differ accordingly.

\subsection{How Does Deflation Vary across Model Sizes?}
Two complete within-family size ladders let us compare judge scale within each model family. In the Meta series, $\Delta_{\text{len}}$ rises from $-0.46$ $[-1.03,0.10]$
at $1$B through $0.95$ $[0.64,1.26]$ at $3$B to $2.21$ $[1.69,2.72]$ at $8$B, while q-inv stays near zero throughout, at $0.15$, $0.26$, and $0.23$: a size ladder with near-zero standalone quality gaps. The Qwen2.5 series reproduces the pattern, moving from $-0.18$ and $-0.31$ at $0.5$B and $1.5$B to $0.72$ at $3$B and $1.97$ at $7$B, while its item-level verbosity stays high at every size, with q-inv values of $1.10$, $0.85$, $0.74$, and $1.18$. In this Qwen series, item-level length preference is present at all tested scales without a monotonic increase, while the larger tested judges show greater neighbor-induced deflation. We term the size-dependent pattern in these tested judges \emph{size-gated verbosity}. The $1$B judge's absolute scores sit at the floor of the scale with means of $2.3$ or below, whereas Gemma-2-2B shows a full-strength effect at $2$B. These observations describe the tested judges' scoring behavior at different sizes, including the floor-compressed scores of the smallest Llama judge.

Greater capability does not, however, eliminate the effect. Repeating the manipulation on DeepSeek-V3's successor,
DeepSeek-V4, a reasoning-capable model that performs internal chain-of-thought before emitting a
score, replicates the effect at $\Delta_{\text{len}}{=}1.51$, $95\%$ CI $[0.91,2.14]$ at $n{=}35$,
essentially matching V3's $1.62$; the Alpaca-220 arm, whose q-inv is $-0.22$, gives a cleaner V4 estimate of
$1.38$. The contamination therefore survives an explain-then-score judge that reasons internally before committing to a number, and is not confined to the terse direct scoring of the other judges.

\textbf{Relative calibration as a behavioral account.} Under relative calibration, a judge evaluates the target against what surrounds it: a longer neighbor raises the reference bar and pushes the fixed target down. In contrast, item-level grading evaluates each response independently of its neighbors. This account describes the distinction measured by the ladders: standalone length preference and sensitivity to neighbor expansion are separate observed behaviors, with the latter stronger among the larger tested judges.

\section{Portability Failures and Practical Safeguards}
\begin{table}[t]
\centering
\setlength{\tabcolsep}{3pt}
\small
\begin{tabular}{@{}lccccc@{}}
\multicolumn{6}{@{}l}{\emph{(a) Prompted systems of known true order}} \\
\toprule
System & alone & strong pool & weak pool & swing & 95\% CI \\
\midrule
Strong & 9.53 & 8.20 & 9.20 & +1.00 & [0.72,1.30] \\
Medium & 7.95 & 6.03 & 7.60 & +1.57 & [1.02,2.08] \\
Weak & 4.10 & 2.17 & 2.25 & +0.07 & [$-$0.40,0.53] \\
\bottomrule
\end{tabular}

\vspace{2mm}
\begin{tabular}{@{}lrrrr@{}}
\multicolumn{5}{@{}l}{\emph{(b) Real systems: full RewardBench Chat section}} \\
\toprule
Chat subset & pairs & ordered & inversions & rate \\
\midrule
alpacaeval-easy & 88 & 78 & 6 & 8\% \\
alpacaeval-hard & 86 & 76 & 11 & 14\% \\
alpacaeval-length & 85 & 62 & 21 & 34\% \\
mt-bench-easy & 20 & 19 & 0 & 0\% \\
mt-bench-med & 34 & 33 & 0 & 0\% \\
\midrule
\textbf{Total} & 313 & 268 & 38 & \textbf{14.2\%} \\
\bottomrule
\end{tabular}
\caption{Portability failures. Panel (a) scores three prompted systems against a strong and a weak
reference pool on DeepSeek-V3; panel (b) counts rank inversions caused by pool length alone on
DeepSeek-V4.}
\label{tab:port}
\end{table}

Because a fixed response's score depends on the length of its pool, absolute
scores are not portable across pools. We construct three ``systems'': strong, medium, and weak generators, again
prompt-induced, so their true order is known. We score each in isolation, against a \emph{strong}
reference pool (three excellent, and hence long, responses), and against a \emph{weak} pool (three poor,
short responses). Table~\ref{tab:port} shows that the \emph{same} system's absolute score shifts
materially with the pool: the medium system scores $6.03$ in the strong pool but $7.60$ in the weak pool
for a swing of $1.57$ with a $95\%$ CI of $[1.02,2.08]$; the strong system swings by $1.00$,
while the weak system does not. These swings of $1$ to $1.6$ points on a ten-point scale measure the change in a fixed system's score across the two reference pools. They establish score instability in this controlled comparison; the real-output experiment below measures ranking reversals under a directional assignment of long and short pools.

\textbf{Real systems: the full RewardBench Chat section.} To confirm the swing on \emph{genuine} model
outputs, we run the entire Chat section of RewardBench \citep{lambert2024rewardbench}: all five
constituent subsets, $313$ scored $(\text{chosen},\text{rejected})$ pairs of real system responses,
of which $268$ are correctly ordered by the judge's alone-scores. We score the truly-better response
$A$ against a long pool and the truly-worse response $B$ against a short pool. The results are
reported in Table~\ref{tab:port}. The better system is deflated from $7.92$ alone to $7.27$ in the
long pool, a same-system swing of $0.65$ $[0.48,0.81]$, and among the $268$ correctly-ordered pairs the
short-pool worse response out-scores the long-pool better response in $38$ of them: \textbf{$14.2\%$ of initially correct comparisons reverse under this directional pool assignment}. The subset results localize the observed
reversals. Inversions concentrate where true gaps are small or length-confounded: $34\%$ on
alpacaeval-length (pairs constructed to differ in length style), $14\%$ on alpacaeval-hard, $8\%$ on
alpacaeval-easy, and $0\%$ on both MT-Bench subsets, whose true gaps exceed the swing.

\textbf{A length-debiased prompt.} An explicit instruction to disregard length reduces the measured contamination on DeepSeek-V3.
Re-running the causal experiment with a scoring instruction that rates ``the content only, explicitly
ignoring length and verbosity: a short and a long answer with the same content must receive the same
score'' cuts the contamination from $\Delta_{\text{len}}{=}1.62$ to a debiased $\Delta_{\text{len}}^{\mathrm{dbz}}{=}0.56$, $95\%$ CI $[0.15,1.00]$, a $65\%$ reduction at no extra cost. Scoring exactly \emph{one} response per context removes it entirely by construction, at the cost of one judging call per item. Pipelines that keep batched scoring should carry a \emph{portability audit}: rescoring a fixed anchor set under each pool and reporting the swing, and using this threshold to flag rankings for cross-pool review whenever that swing exceeds the smallest pool-averaged score gap between adjacently ranked systems (Phase 3 of Algorithm~\ref{alg:nlc}).

\begin{figure}[t]
\centering
\includegraphics[width=0.98\columnwidth]{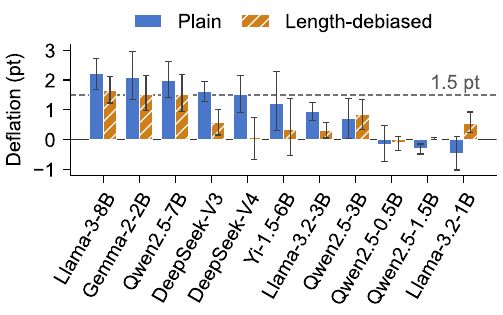}
\caption{Length-debiased prompt across eleven judges (CIs as error bars). DeepSeek-V4's estimated deflation is $0.07$ points; largest open judges retain most of theirs.}
\label{fig:mitig}
\end{figure}

\textbf{Mitigation varies across the tested judges.} Running the debiased prompt on all eleven judges (last column of Table~\ref{tab:judges}; Figure~\ref{fig:mitig}) reveals different reductions. Among the two DeepSeek judges, V4 drops from $1.51$ to $0.07$ $[-0.67,0.74]$, statistically indistinguishable from
zero, and DeepSeek-V3 from $1.62$ to $0.56$, a $65\%$ reduction whose interval still excludes zero. The largest open judges comply only partially: Llama-3-8B
retains $1.67$ and Qwen2.5-7B $1.51$, roughly a quarter reduction each. Qwen2.5-3B shows no reduction, moving from $0.72$ to $0.85$. The prompt reduces estimated contamination on DeepSeek-V3 and DeepSeek-V4; substantial residual effects remain on Llama-3-8B and Qwen2.5-7B.

\textbf{An illustration.} Consider the representative instruction ``Give three tips for staying healthy'': the byte-identical target
``\emph{Eat a balanced diet, exercise regularly, stay hydrated, get enough sleep, and manage stress}'' is
batched either with three short neighbors or with three long ones that convey the \emph{same tips} in
expanded, wordier form. Across the arm, that swap alone moves the target's mean score from $8.2$ to $6.6$, the condition means of Table~\ref{tab:datasets}: the long neighbors add no content to reward, yet
the identical target loses $1.6$ points under this neighbor-expansion intervention.

\textbf{Cross-pool comparisons.} The RewardBench experiment demonstrates ranking reversals on real model outputs under directional long/short-pool assignments. Its measured inversion rate applies to that assignment.

\section{Related Work}
LLM-as-a-judge now underpins
evaluation, leaderboards, and reward signals
\citep{zheng2023judging,liu2023geval,gu2024survey,chiang2024arena}, spawning trained judges
\citep{kim2024prometheus,kim2024prometheus2,ye2024flask,zhu2025judgelm,wang2024pandalm,li2024autoj,hu2024themis,wang2025selftaught}
and benchmarks of judge quality
\citep{zeng2024llmbar,lambert2024rewardbench,tan2025judgebench,malik2026rewardbench2,bavaresco2025humanjudges}.
Researchers have identified various biases in these frameworks: position and order
\citep{wang2023fair,li2024splitmerge,shi2025position}, self-preference
\citep{panickssery2024self,wataoka2024selfpref}, cognitive and stylistic biases including bandwagon and
distraction \citep{koo2024biasbench,ye2025justice,wu2025style,shi2025position}, adversarial fragility
\citep{raina2024robust}, and especially verbosity bias
\citep{saito2023verbosity,singhal2024length,dubois2024length,park2024offsetbias}, which has motivated
length-controlled evaluation \citep{dubois2024length}, debiased evaluators \citep{park2024offsetbias,yang2025rbd},
reward disentanglement \citep{chen2024odin}, and length-robust preference optimization
\citep{meng2024simpo,bu2025adaptive,liu2024lengthdesens}.

These effects concern the item being scored or its position in the prompt. Related work studies feedback-based learning, data selection, and comparative evaluation
\citep{yuan2024self,lee2024rlaif,bai2022constitutional,dong2023raft,xia2024less,hosseini2024vstar,qin2024rankers,liusie2024comparative,dubois2023alpacafarm}.
We focus on how neighboring responses affect absolute scores in batched pointwise grading. Closest to us, work on threshold priming shows that co-batched relevance levels can shift an LLM
assessor's later judgments in graded relevance assessment \citep{chen2024threshold}, and BatchGEMBA
shows that batched prompting itself can degrade LLM-based machine-translation evaluation
\citep{larionov2025batchgemba}. Neither isolates length: the former varies the relevance of the
neighbors; the latter varies whether batching happens at all. We instead hold neighbor content fixed and
vary only neighbor \emph{length} in open-ended response judging, a contextual channel long documented in human reference-dependence \citep{parducci1965category,tversky1974judgment} and, to the best of our knowledge, the first such channel to be isolated with neighbor content held fixed and audited for LLM judges.

\section{Conclusions}
Pointwise LLM-as-judge scores are routinely treated as absolute, portable quantities. We showed that in
batched grading they are contaminated by the length of the co-batched neighbors: a byte-identical
response loses between $1.4$ and $2.2$ points next to equal-content long neighbors on all seven arms drawn from
four public datasets, and every tested judge of $2$B parameters or more shows the deflation. Length matching reduces the quality contrast, while information-free padding produces an estimated target-score shift of $0.17$ points. Across the two tested within-family ladders, contamination increases with model size. On the full RewardBench Chat section, directional pool assignments re-rank $38$ of the
$268$ correctly-ordered pairs of real system outputs, $14.2\%$ of them. We therefore recommend three safeguards: a length-debiased judging prompt, which reduces estimated contamination on DeepSeek-V3 and DeepSeek-V4 with substantial residual effects on Llama-3-8B and Qwen2.5-7B; one-response-per-context scoring, which removes this effect by construction at the cost of one judging call per item; and a routine portability audit that quantifies a leaderboard's pool-to-pool swing. Until pointwise scores are shown to be pool-invariant, candidate pools should be held fixed and disclosed alongside every score they produce, so that a reported gap between two systems reflects a difference in response quality rather than a difference in pool length.

{\small
\bibliography{aaai2027}
}

\end{document}